\documentclass[a4paper,twoside]{article}

\usepackage{epsfig}
\usepackage{subcaption}
\usepackage{calc}
\usepackage{amssymb}
\usepackage{amstext}
\usepackage{amsmath}
\usepackage{amsthm}
\usepackage{multicol}
\usepackage{pslatex}
\usepackage{natbib}   % natbib works directly with apalike.bst; apalike.sty itself is not needed and conflicts with it (\bibhang redefinition)
\usepackage[hyphens]{url}   
\usepackage[bottom]{footmisc}

\usepackage[hidelinks]{hyperref}

\IfFileExists{algorithm2e.sty}{\usepackage{algorithm2e}}{%
  \newcommand{\SetAlCapHSkip}[1]{}%
  \newcommand{\SetAlCapNameFnt}[1]{}%
}
\usepackage{SCITEPRESS}  
\usepackage{makecell} 
\usepackage{booktabs} 
\usepackage{multirow} 
\usepackage{array} 
\usepackage{stfloats}
\usepackage{float}
\usepackage{placeins}
\usepackage{flushend}   % balances the two columns on the last page
\usepackage{titlesec}

\usepackage{orcidlink}

\usepackage{tikz}
\usetikzlibrary{arrows.meta,positioning,shapes.geometric,fit,backgrounds,calc}

\renewcommand{\orcidAuthor}[1]{\href{https://orcid.org/#1}{\includegraphics[width=0.3cm]{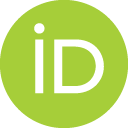}}}

\newif\ifshowsurgeonboxes
\showsurgeonboxesfalse
\newcommand{\surgeoninput}[1]{\ifshowsurgeonboxes\par\smallskip\noindent
  \fcolorbox{orange!70!black}{orange!8}{\parbox{\dimexpr\columnwidth-2\fboxsep-2\fboxrule\relax}{%
  \footnotesize\textbf{[Clinical co-author input -- Y.~J.~Ng]} #1}}\par\smallskip\fi}

\begin{document}

\newcommand{\B}[2]{\ifnum#1=1 \textbf{#2}\else #2\fi}

\title{Organ-System Representation Learning for Interpretable Pre-operative Mortality Prediction}

\titlespacing*{\section}{0pt}{*1.5}{*0.8}
\titlespacing*{\subsection}{0pt}{*1.2}{*0.6}
\titlespacing*{\subsubsection}{0pt}{*1.0}{*0.5}
\newcommand\Mark[1]{\textsuperscript#1}
\author{Thrisha Rajkumar\Mark{1}\orcidAuthor{0009-0007-7480-0341},
        James Pope\Mark{1}\orcidAuthor{0000-0003-2656-363X},
        Natalie Blencowe\Mark{2}\orcidAuthor{0000-0002-6111-2175},
        Yuki Ng\Mark{3}\orcidAuthor{0000-0002-8374-4085}
    \affiliation{\Mark{1} School of Engineering Mathematics and Technology,
University of Bristol, UK}
    \affiliation{\Mark{2} Bristol Medical School, UK}
\affiliation{\Mark{3} University Hospitals Bristol and Weston NHS Foundation Trust, UK}
    \email{thrisharajkumar5@gmail.com, jp16127@bristol.ac.uk, Natalie.Blencowe@bristol.ac.uk, Yuki.Ng@uhbw.nhs.uk}
}


\abstract{
Representation learning can compress complex clinical records into a single patient embedding for downstream tasks such as mortality prediction. The problem is that the learned features have no obvious clinical meaning, making it difficult for clinicians to tell why a model predicts high or low risk for an individual patient. We extend this approach by organising pre-operative data into eight organ systems and using a shared transformer to learn a separate embedding for each system through self-supervised pretraining. We then fine-tune the model to predict in-hospital death within 30 days of the last recorded operation, combining the embeddings with whole-patient information so that clinicians can inspect how each system raises or lowers the predicted risk. In the full INSPIRE cohort of 99,886 patients, the model achieved an AUROC of 0.918 and an area under the precision-recall curve (AUPRC) of 0.353 on 19,978 held-out patients. It outperformed ASA and NEWS2 individually, but the difference in AUPRC compared with seven-variable logistic regression was not statistically significant (paired difference +0.027, 95\% CI -0.068 to +0.117). In a mortality-enriched subset of 10,942 patients, an earlier model version produced additive terms that summed exactly to the prediction logit. However, two organ-system terms were more sensitive to other systems' inputs than to their own. This work introduces a way to structure learned patient representations around clinically recognisable organ systems and tests how faithfully the resulting contributions reflect each system's inputs.
}

\maketitle \normalsize \setcounter{footnote}{0}
\raggedbottom

\begin{figure*}[t]
\centering
\includegraphics[width=\textwidth]{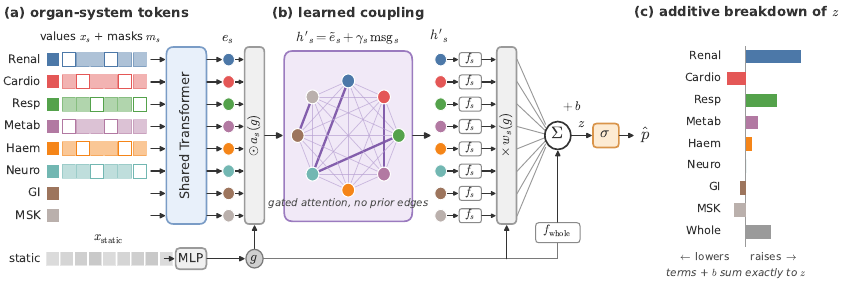}
\caption{Model architecture. \textbf{(a)}~Each organ system is tokenised separately: a summary
token of its own static features plus, for the six physiological systems, 24 value/mask tokens
(GI and MSK have the summary token only). One shared transformer encodes every system into
$e_s$, which is rescaled by the whole-patient embedding $g$. \textbf{(b)}~A gated attention
layer exchanges messages between all eight systems with no prior edges. \textbf{(c)}~System
heads $f_s$, weighted by $w_s(g)$, plus the whole-patient head and bias sum exactly to the
logit $z$, giving a per-system breakdown (values illustrative). Because modulation, coupling
and arbitration mix information before the sum, an organ-labelled term is not guaranteed to
depend only on that organ's inputs.}
\label{fig:overview}
\end{figure*}

% \section{\uppercase{Introduction}}
% \label{sec:introduction}

\section{Introduction}
\label{sec:introduction}
Pre-operative risk assessment must combine physiological measurements, diagnoses and surgical
context while explaining the basis of a prediction. Fixed clinical scores and flexible
machine-learning models offer different trade-offs between predictive performance and
transparency. Prior work has applied deep learning to peri-operative time series
\citep{shickel2023}, but predictive discrimination alone does not establish that an explanation
is specific to a named organ system or reproducible across model fits.

We investigate these questions using INSPIRE \citep{inspire2022}. The present experiment is a
completed 10,942-patient subset run, supplemented by a fully logged evaluation on all
99,886 source patients with paired clinical baselines (Section~\ref{sec:fullcohort}). It uses
information available immediately before operating-room entry to predict in-hospital death
within 30 days of the patient's last recorded operation. The model groups inputs
into eight organ systems, shares transformer weights across these groups, and exposes an
additive decomposition of its final logit. Whole-patient modulation, learned coupling and
arbitration allow interactions; consequently, the named output terms must be tested rather
than assumed to depend only on their own systems.

The contributions are: (i) a two-phase, system-organised transformer evaluated against logistic
regression, gradient boosting and established clinical scores (ASA, NEWS2, POSSUM and P-POSSUM)
on the same patient split; (ii) discrimination, operating-point and calibration results with
patient-bootstrap intervals and a three-seed ensemble; (iii) a cross-learning ablation and
empirical checks of coupling reproducibility, system specificity and sampling behaviour; and
(iv) a proposed phase-aware extension, PACO-Net, for future work. Discrimination is comparable
to gradient boosting and exceeds the clinical scores, while individual learned links are not
yet stable across seeds. HFRS is included as an input; its
incremental value and elective-versus-emergency interaction are not established by this run.

Section~\ref{sec:relatedwork} gives the conceptual background,
Section~\ref{sec:methodology} describes the implemented model and evaluation,
Section~\ref{sec:application} defines the analysed cohort, and
Section~\ref{sec:results} reports the completed results. Section~\ref{sec:clinicalreview}
describes the clinical review, and Section~\ref{sec:conclusion} concludes and outlines future
work. Supplementary diagnostics appear in Appendix~\ref{sec:supplement}.

\section{Background and Related Work}
\label{sec:relatedwork}
\subsection{Clinical scores, tabular models and frailty}
Clinical scores such as NELA \citep{nela} provide explicit risk equations, whereas tabular
models learn associations from a selected feature representation. We use logistic regression,
histogram-based gradient boosting and the POSSUM and P-POSSUM surgical risk scores
\citep{copeland1991possum,prytherch1998ppossum}, computed from pre-operative items, as direct
comparison models. NELA is background context rather than an evaluated comparator, because it
is validated only for emergency laparotomy.

The Hospital Frailty Risk Score (HFRS) \citep{gilbert2018} provides a diagnosis-based measure
of frailty. The implementation applies it to patients aged 75 or older and includes it in
the static vector. Whether HFRS adds information beyond physiological measurements, and whether
that contribution differs between elective and emergency surgery, requires dedicated
feature-ablation and stratified analyses. These analyses remain planned; the present results
do not test conditional independence of frailty and mortality.

\subsection{Temporal models and additive outputs}
RETAIN \citep{choi2016retain} and deep learning approaches to peri-operative prediction
\citep{shickel2023} motivate models that use longitudinal observations. Their published
performance is contextual rather than a direct benchmark here because populations, available
inputs and outcome definitions differ.

Neural Additive Models \citep{agarwal2021nam} motivate an output expressed as a sum of learned
terms. Our architecture uses one term per organ system plus a whole-patient term. However,
learned interactions occur before summation and patient-specific arbitration changes each
system's weight. Thus exact logit decomposition is retained, but the stronger property of
independent shape functions over disjoint raw inputs is not. We evaluate the extent to which
each system's answer depends on its own inputs.

Learned multi-organ interaction models \citep{zeng2025iocmt} motivate the coupling mechanism.
The clinically described cardiorenal relationship \citep{ronco2008cardiorenal} provides one
qualitative reference, but no heart--kidney prior is supplied in this run. Attention weights
represent model information routing; they are not estimates of causal physiological effects
or conventional feature correlations.

\subsection{Scope of explanation and future extensions}
Concept bottleneck models \citep{koh2020cbm} and temporal attribution methods such as TimeSHAP
\citep{bento2021timeshap} offer complementary directions for explaining predictions. Neither is
evaluated here. A future phase-aware model, PACO-Net (Figure~\ref{fig:paconet}), could also extend the
pre-operative window and use a discrete-time survival formulation \citep{wang2022survtrace}. These extensions are
separate from the current binary classification experiment. NEWS2 \citep{rcp2017news2} is used
as an auxiliary input and sampling diagnostic, not as a substitute for validating the model's
explanations or clinical usefulness.

\section{Methodology}
\label{sec:methodology}
\begin{figure*}[t]
\centering
\includegraphics[width=\textwidth]{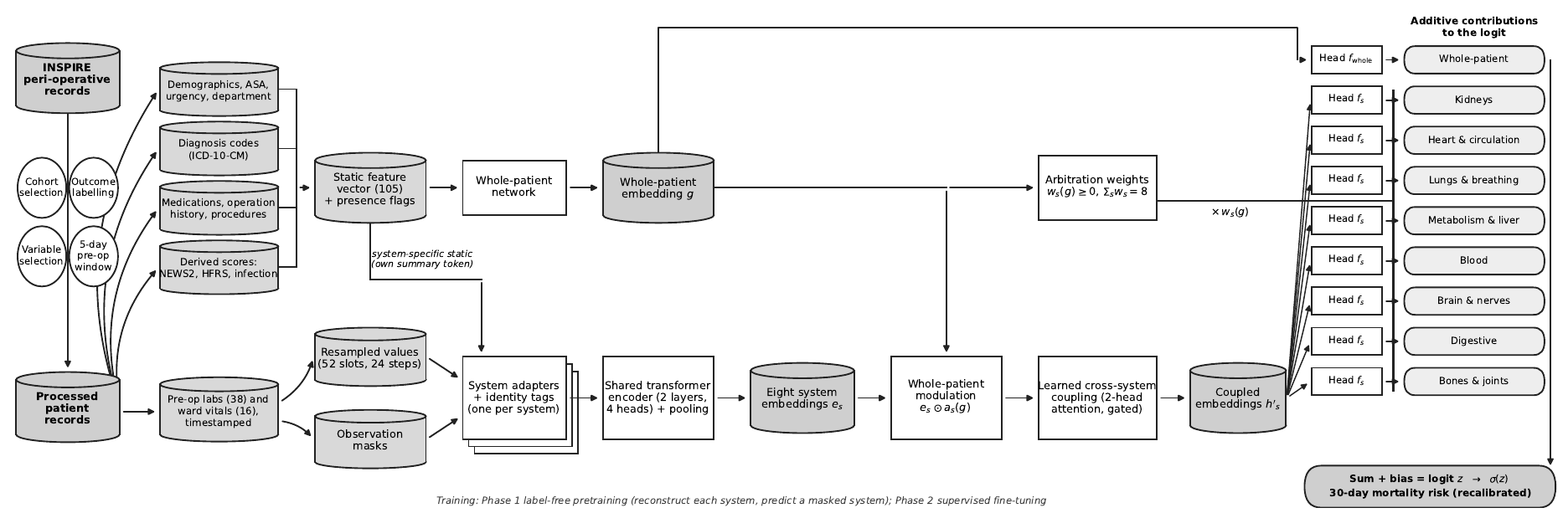}
\caption{End-to-end pipeline. INSPIRE records are filtered, labelled and restricted to the
five days before the index operation. Static information forms a feature vector read by the
whole-patient network. Laboratory and ward-vital series are resampled to 24 steps with
observation masks and passed through system-specific adapters and a shared transformer. The
whole-patient embedding $g$ modulates the system embeddings, sets the arbitration weights
$w_s(g)$ and feeds its own head. After learned coupling, each system head produces an additive
contribution to the logit. The weighted contributions and bias give the logit $z$, and
$\sigma(z)$ is recalibrated on validation data.}
\label{fig:pipeline}
\end{figure*}

Figure~\ref{fig:overview} shows the model architecture, and
Figure~\ref{fig:pipeline} shows the end-to-end pipeline from source records to the
per-system output.

\subsection{Prediction unit, window and outcome}
Each prediction concerns one patient, anchored to the operation with the latest
operating-room entry time, $t_{\mathrm{orin}}$. Laboratory and ward-vital inputs are restricted
to the five days immediately preceding that operation:
\begin{equation}
[t_{\mathrm{orin}}-5\times24\times60,\ t_{\mathrm{orin}}-1].
\end{equation}
Times are in minutes relative to admission. Intra-operative vital streams are not parsed
in this pre-operative configuration. The implemented label is
\begin{equation}
\begin{aligned}
y&=\mathbf{1}\{t_{\mathrm{death}}\ \text{recorded}\}\\
 &\quad\cdot\mathbf{1}\{t_{\mathrm{death}}<t_{\mathrm{orout}}+43{,}200\},
\end{aligned}
\end{equation}
where $t_{\mathrm{death}}$ is the in-hospital death timestamp and $t_{\mathrm{orout}}$ is
exit time for the last operation; records lacking the required exit time remain negative
in the implementation. The implemented comparison has no explicit lower bound on death time.
Timestamp-order validation and alternative index-operation definitions should therefore
accompany full-cohort evaluation. This target is not all-cause 30-day mortality after every
operation, nor does the observation window establish availability before the decision to operate.
Identifying an operation as the \emph{last} one also uses information that is not available
prospectively: at the time of a real pre-operative assessment it is unknown whether further
operations will follow. A deployable formulation would score every operation (or the first
operation of an admission) and attach the outcome window to that operation.

\subsection{Inputs and preprocessing}
Table~\ref{tab:featuregroups} lists the 52 routed time-series input slots. The source schema's
126 time-varying parameters (38 laboratory, 16 ward-vital and 72 intra-operative types) should
not be confused with the inputs used by this pre-operative model. A routed slot need not
contain observations for every patient. The 105-dimensional static vector includes
demographics, ASA, urgency, department, body measurements, diagnosis counts/flags, HFRS,
NEWS2 summaries, infection indicators, medication summaries and operation history. Nine
signals (creatinine, potassium, glucose, WBC, lactate, haemoglobin, heart rate, mean arterial
pressure and SpO$_2$) contribute 36 mean/minimum/maximum/standard-deviation summaries;
three additional features count hypotension readings and selected medication administrations.
System-specific static inputs are routed to their respective encoders; the whole-patient
layer receives the complete static vector.

\begin{table*}[t]
\caption{Inputs routed in the completed pre-operative run. Counts exclude parallel masks and
static features. GI and MSK use static summary tokens through the same shared encoder body.
The source identifier \texttt{lacate} denotes lactate.}
\label{tab:featuregroups}
\centering\small
\begin{tabular}{@{}p{2.5cm}rp{11.8cm}@{}}
\toprule
System & Slots & Time-series inputs or static-only inputs \\
\midrule
Renal & 10 & bun, calcium, chloride, creatinine, ica, phosphorus, potassium, sodium, crrt, uo \\
Cardiovascular & 8 & ck, ckmb, troponin\_i, hr, nibp\_sbp, nibp\_dbp, nibp\_mbp, iabp \\
Respiratory & 11 & be, hco3, paco2, pao2, ph, sao2, fio2, rr, spo2, vent, ecmo \\
Metabolic/hepatic & 10 & albumin, alp, alt, ast, glucose, hba1c, lacate, total\_bilirubin, total\_protein, bt \\
Haematology & 10 & aptt, crp, fibrinogen, hb, hct, lymphocyte, platelet, ptinr, seg, wbc \\
Neurological & 3 & gcs\_e, gcs\_m, gcs\_v \\
Gastrointestinal & 0 & GI diagnosis count/flag and department indicator (static) \\
Musculoskeletal & 0 & MSK diagnosis count/flag and department indicator (static) \\
\bottomrule
\end{tabular}
\end{table*}

Each physiological stream is resampled to 24 evenly spaced points across the window. The
nearest observation is assigned when it falls within one grid step; remaining cells are
missing. Masks mark this assignment before imputation, rather than exact measurement at the
grid timestamp. The configured rule-based ``decision-tree'' imputation interpolates fast-changing
signals with fading toward the training mean, forward-fills slower signals, and uses
training-population fallback statistics when observations are absent. It is not a fitted
classification-tree imputer. Static values are median-filled. Imputation statistics and
standardisation are fitted on the initial training split and then applied to validation and
test patients. A separate infection feature uses the 75th percentile of all loaded CRP values
(8.3 in this run), without restricting that calculation to training patients or pre-operative
windows; this data-derived threshold should be moved to training-only estimation in
a subsequent evaluation. The current run is therefore not a complete audit of all
preprocessing leakage risks.

\paragraph{Clinical review of system assignment.}
The feature-to-system routing in Table~\ref{tab:featuregroups} was reviewed by the clinical
co-author. Most assignments were accepted, but the review emphasised that several inputs are
physiologically multi-system rather than organ-specific: electrolytes (sodium, potassium,
chloride, ionised calcium, phosphate) also reflect metabolic, cardiac and neurological state;
lactate and CRP are systemic markers of hypoperfusion and inflammation; urine output and CRRT
use depend on cardiovascular state and medication; temperature is regulated centrally and by
the circulation; ECMO supports both respiratory and cardiovascular failure; and FiO$_2$ is
largely determined by the oxygen-delivery device (21\% on room air, up to 100\% via
non-rebreather or anaesthetic circuit). The current model assigns each input to exactly one
system, so these signals can reach other systems only through whole-patient modulation and
learned coupling. The single-membership assignment is therefore a modelling convention, not a
physiological claim, and it is one plausible contributor to the limited own-system specificity
reported in Section~\ref{sec:results}. Allowing multi-system membership or a separate
``systemic markers'' group (lactate, CRP, electrolytes) is a planned ablation.

\subsection{Shared organ-system encoder and fusion}
\label{sec:foursystem}
Eight systems use separate input adapters and system-identity tags but one shared transformer
body (embedding dimension 32, four attention heads, two layers). A summary token represents
each system's static inputs; six systems also have 24 physiological tokens containing values
and masks. GI and MSK have only the summary token. Token outputs are mean-pooled.

The whole-patient layer reads all static inputs and per-feature time-series and mask means.
It produces a context embedding and channel-wise scaling of each system embedding in the
range 0.5--1.5. A learned, two-head coupling layer then exchanges messages between all eight
systems, excluding self-attention on its diagonal. There are no specified prior links and
no manual renal--cardiac interaction feature. Patient-specific arbitration, derived from the
whole-patient embedding, assigns nonnegative system weights whose mean is one.

\begin{equation}
\begin{split}
 z(x)&=b+f_{\mathrm{whole}}(g(x))+
       \sum_{s=1}^{8}w_s(g(x))f_s(h'_s(x)),\\
 \widehat p(x)&=\sigma(z(x)).
\end{split}
\end{equation}
Here $h'_s$ includes whole-patient modulation and coupling. The nine reported contributions
and bias reconstruct $z$ exactly. They do not sum to probability, and an organ-labelled term
can depend on other systems (Figure~\ref{fig:overview}).
The complete model has 189,973 parameters, including reconstruction components; the shared
organ-system encoder accounts for 40,672 parameters.

\subsection{Pretraining and supervised fitting}
Label-free pretraining uses real training patients after Tomek cleanup. It jointly reconstructs
each system's own inputs and predicts a randomly hidden system from the others. Time-series
reconstruction is weighted by the pre-imputation masks. Pretraining uses AdamW with learning
rate $10^{-3}$ and weight decay $10^{-2}$. Fine-tuning updates all model weights, with learning
rates $5\times10^{-5}$ for encoder parameters and $5\times10^{-4}$ for other parameters.
The loss is positive-weighted binary cross-entropy plus arbitration regularisation
(coefficient $10^{-3}$); batch size is 256. Organ-system dropout is 0.1 and the masked-system pretraining loss has weight 1.0.

Pretraining and fine-tuning have caps of 30 and 60 epochs and patience eight. The main run
stops pretraining at logged epoch 27 and fine-tuning at epoch 12, restoring the best
fine-tuning checkpoint at epoch 4 (zero-based indices), selected by validation AUPRC.
The ensemble averages predicted probabilities from three models trained on the same split
with seeds 42, 143 and 244.

\subsection{Sampling and NEWS2 diagnostics}
\label{sec:imbalance}
Grouped SMOTENC \citep{smote2002} operates on training static vectors within department/ASA
strata, targeting a 1:10 minority-to-majority ratio subject to synthesis caps. Tomek cleanup
then removes majority boundary examples. Synthetic static vectors are paired with real
minority-patient sequence donors; sequences are not generated by SMOTENC. Two augmented
copies of each real positive training patient add magnitude jitter and time masking. A
balanced batch sampler targets approximately 10\% positive examples and the final loss uses
positive weight 9.0. These settings supersede the raw class-ratio weight.

NEWS2 summaries are included before synthesis. The implementation uses SpO$_2$ Scale 1,
a GCS-based consciousness approximation, and missingness/carry-forward rules for incomplete
observation sets. Missing oxygen-support data are treated as room air and missing consciousness as alert
in the configured implementation. Passing scoring self-tests does not validate these approximations clinically.
We compare real-positive and synthetic NEWS2 distributions, check configured score bounds,
and recompute scores following sequence augmentation.

\subsection{Evaluation protocol and comparison models}
Patients are split once into stratified training, validation and test sets (60/20/20\%).
No synthetic or augmented records enter validation or test evaluation. AUPRC is implemented
as average precision and is reported alongside AUROC. Headline DNN and ensemble 95\%
intervals are percentile intervals from 1,000 patient-bootstrap resamples of the fixed test
predictions. They do not incorporate retraining or split uncertainty.

Logistic regression ($C=0.1$, balanced class weights) and histogram gradient boosting
(400 maximum iterations, learning rate 0.05, balanced class weights and internal early
stopping) use the full initial real training split. Their inputs combine the same static
vector with time-series means and ever-observed indicators. Thus they share the patient
split and source features, but not the DNN's synthetic/augmentation recipe. Their logged
AUPRC intervals use 300 bootstrap resamples. No paired significance test was performed for
these two models because their per-patient predictions were not retained.

Clinical baselines were added after the main run, on the identical cohort, label and split
(reconstructed from the pipeline's seeds and verified against the logged split counts):
ASA class alone, the emergency flag alone, and the worst pre-operative NEWS2 within the same
five-day window, each used directly as a score without fitting; and a logistic regression on
ASA, age, sex and emergency status, with and without NEWS2 (maximum, mean and an availability
flag). The regressions use standardised inputs, balanced class weights and training-split
median imputation. These baselines use 1,000 patient-bootstrap resamples, matching the DNN.

We also score the POSSUM physiological score and the Portsmouth P-POSSUM mortality risk
\citep{copeland1991possum,prytherch1998ppossum} from the same five-day pre-operative window.
Operative items that are unknown before surgery (operative severity, multiple procedures, blood
loss and peritoneal soiling) take their minimum score. Cardiac and respiratory history and the ECG
item are approximated from pre-operative diagnosis codes and medications, and missing physiology
also scores the minimum. This pre-operative POSSUM is therefore an approximation of the full score.
The NELA risk model \citep{nela} is not evaluated. It is derived and validated only for emergency
laparotomy, and it requires inputs that INSPIRE does not record in structured form: urgency in hour
bands (only a binary emergency flag is available), surgical indication (sepsis, ischaemia, bleeding),
degree of peritoneal soiling and malignancy stage. Applying it to this mixed-specialty cohort would
fall outside its validated population.

The operating threshold maximises F1 on validation predictions. A separate logistic
recalibrator is fitted to validation logits and applied to test probabilities. Threshold
results below refer to the raw single-model score, not the ensemble or recalibrated score.
Learned coupling is summarised over validation plus test patients (4,377 total) and compared
across seeds. A perturbation diagnostic shuffles own-system versus other-system inputs in
one randomly ordered 1,024-patient test batch, with three repetitions. Its own-system share is
$\Delta_{\rm own}/(\Delta_{\rm own}+\Delta_{\rm other})$, using mean absolute changes in the
system answer before arbitration. This is a model diagnostic, not a causal attribution measure.

\paragraph{Cross-learning ablation.} To test whether information sharing between organ systems
helps, three models are trained on the same subset, split and seed (42) by the same training
function, switching components on one at a time. Model~A uses isolated organ encoders, so each
organ term sees only its own inputs and the risk is the sum of organ terms. Model~B adds the
learned coupling layer. Model~C adds the whole-patient layer and arbitration and is the full
model. B$-$A measures the effect of cross-learning and is reported here. Differences are paired bootstrap estimates on identical test patients (1,000 resamples).
Model~C is retrained within the ablation, so its score can differ slightly from the main run.

% \FloatBarrier keeps each section's figures/tables from drifting into the next section.
\FloatBarrier
\section{Application}
\label{sec:application}
\subsection{Source population and analysed subset}
INSPIRE is a single-centre Korean peri-operative dataset \citep{inspire2022}. The project
source inventory describes approximately 99,886 patients and 130,960 operations; the current
experiment does not analyse all of them. It loads all 942 records from the source ``died''
folder and a random capped sample of 10,000 records from ``survived'', before recomputing the
outcome. The resulting subset contains 10,942 patients and 14,657 operations, with 469
last-operation 30-day in-hospital deaths (4.29\%) and 10,473 negatives. Folder labels disagree
with the recomputed outcome for 473 patients. These counts do not independently verify the
full-cohort event rate. Table~\ref{tab:cohort} reports the split and sampling flow.

A subsequent uncapped run with the same pipeline loaded all 99,886 patients, of whom 469 meet
the recomputed outcome (0.47\%). The 10,942-patient subset therefore has roughly nine times
the source event rate (4.29\% versus 0.47\%), which inflates precision, AUPRC and raw
predicted risk relative to deployment conditions. In the full cohort, observed mortality
rises steeply with ASA class, from below 3\% in ASA~I--III to about 10\% in ASA~IV, 24\% in
ASA~V and 82\% in ASA~VI. ASA~VI denotes a declared brain-dead organ donor; these patients
are conventionally excluded from peri-operative mortality models because the outcome is
effectively determined before surgery. The present runs retain them, and their exclusion
is required before final reporting.

\begin{table}[t]
\caption{Subset composition and training sampling. Added records are not additional unique
patients. Positive counts in the training-item rows refer to positive-labelled records.}
\label{tab:cohort}
\centering\small
\begin{tabular}{@{}lrr@{}}
\toprule
Stage & Records & Positive \\
\midrule
Loaded patients & 10,942 & 469 \\
Initial training & 6,565 & 281 \\
Validation & 2,188 & 94 \\
Test & 2,189 & 94 \\
Real training after cleanup & 6,542 & 281 \\
Added SMOTENC records & 184 & 184 \\
Added augmented copies & 562 & 562 \\
Training dataset items & 7,288 & 1,027 \\
\bottomrule
\end{tabular}
\end{table}

The pre-operative parse contains 3,510,993 laboratory rows and 9,593,271 ward-vital rows;
no intra-operative vital rows are loaded. NEWS2 is available for 10,555 patients (96.5\%),
and 795 patients have HFRS above zero. Only 45.7\% of NEWS2 observation sets contain all five
core measured vitals; the remaining sets use the configured incomplete-data rules. Feature
coverage is reported in Appendix~\ref{sec:supplement}.

\subsection{Computation and intended scope}
The completed log reports local CPU execution, 189,973 model parameters, and all 13 stages
finishing in 2,344.3 seconds (39.1 minutes including setup). This includes the ensemble and
training-size experiments but excludes the six architecture ablations and imputation-accuracy
benchmarks, which were disabled; the cross-learning ablation (Section~\ref{sec:ablation}) was
run separately. It is not a GPU timing or an estimate of full-cohort runtime.

The intended use is research into risk review immediately before an operation. Mortality
enrichment changes precision and calibration relative to the source population, and neither
external validation nor prospective clinical evaluation is provided. Additive output accounting
is available, but clinically actionable system explanations and patient-level calibrated
uncertainty intervals have not been established.

\FloatBarrier
\section{Results}
\label{sec:results}
\subsection{Discrimination and comparison models}
\begin{figure*}[t]
\centering
\includegraphics[width=\textwidth]{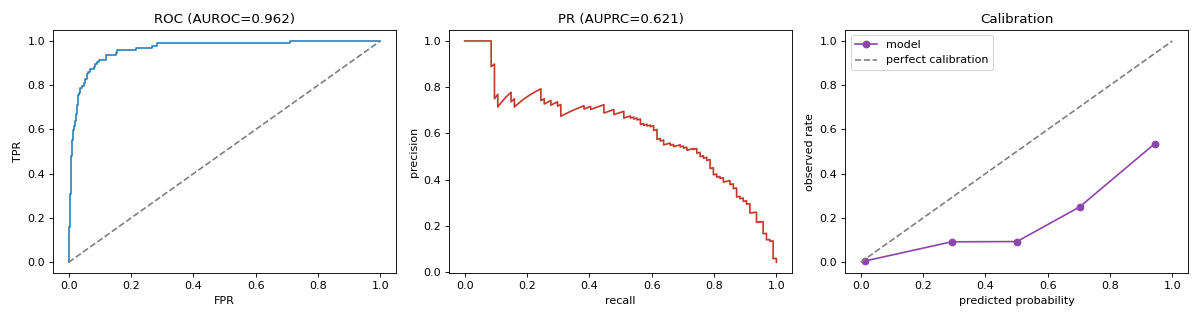}
\caption{Single-model ROC, precision--recall and raw calibration on the test subset.
The average-precision baseline is the test positive fraction, 0.0429. The raw score
systematically overpredicts risk; validation-fitted recalibration is shown separately in
Figure~\ref{fig:calibration}. Curves are for the single model, not the ensemble.}
\label{fig:discrimination}
\end{figure*}

The single DNN achieves test AUPRC 0.621 (95\% CI 0.514--0.717) and AUROC 0.962
(0.942--0.977). The three-model ensemble reaches AUPRC 0.639 (0.529--0.748) and AUROC 0.963
(0.943--0.978). Table~\ref{tab:results} summarises all comparisons on the same test patients.
Gradient boosting matches the single DNN's AUPRC to three decimal places. The ensemble's
higher point estimate does not establish superiority without a paired comparison and broader
repetition. Figure~\ref{fig:discrimination} shows the single-model curves.

The clinical baselines put these figures in context. ASA class alone reaches AUROC 0.840, and
worst pre-operative NEWS2 alone reaches 0.873. The established POSSUM surgical risk score,
computed from pre-operative items, reaches AUROC 0.923 and AUPRC 0.448, and P-POSSUM reaches
AUROC 0.925 and AUPRC 0.466; the DNN exceeds both (AUPRC 0.621). NELA was not evaluated because
it is validated only for emergency laparotomy (Section~\ref{sec:methodology}). A seven-variable logistic regression on ASA,
age, sex, emergency status and NEWS2 achieves AUROC 0.940 (0.911--0.964) and AUPRC 0.610
(0.514--0.707), within the confidence intervals of the single DNN (AUPRC 0.621) and of
gradient boosting. Most of the discrimination available in this subset is therefore captured
by routinely recorded pre-operative information. The case for the organ-system architecture
must rest on its additive accounting and on any calibration or operating-point advantage,
not on discrimination alone. The 48 ASA~VI patients in the subset (brain-dead organ donors)
account for 47 of the 469 positive labels and 11 of the 94 test deaths. Excluding them from
the test set lowers the regression's AUPRC to 0.513 (0.410--0.625) and ASA-alone AUPRC to
0.225, confirming that these near-certain outcomes inflate every model's scores.

\begin{table*}[t]
\caption{Discrimination on the same held-out subset: 2,189 patients, 94 deaths (4.29\%).
Intervals resample fixed test predictions: 300 replicates for the logistic-regression and
gradient-boosting comparators and 1,000 for the DNN, ensemble and clinical baselines.
Clinical-baseline scores are ASA class, emergency flag or worst pre-operative NEWS2 used
directly, logistic regressions fitted on the training split, or pre-operative POSSUM and
P-POSSUM (published equations). Dashes indicate intervals not reported in the completed
log. These are not full-cohort performance estimates.}
\label{tab:results}
\centering\small
\begin{tabular}{@{}lcccc@{}}
\toprule
Model & AUPRC & 95\% CI & AUROC & 95\% CI \\
\midrule
Logistic regression & 0.552 & 0.437--0.660 & 0.933 & -- \\
Histogram gradient boosting & 0.621 & 0.507--0.728 & 0.957 & -- \\
Organ-system DNN (single) & 0.621 & 0.514--0.717 & 0.962 & 0.942--0.977 \\
Organ-system DNN (ensemble of 3) & 0.639 & 0.529--0.748 & 0.963 & 0.943--0.978 \\
\midrule
\multicolumn{5}{@{}l}{\emph{Clinical baselines (same test patients; 1,000 resamples)}} \\
ASA class alone & 0.354 & 0.272--0.442 & 0.840 & 0.798--0.885 \\
Emergency flag alone & 0.146 & 0.103--0.195 & 0.746 & 0.695--0.798 \\
Worst pre-op NEWS2 alone & 0.454 & 0.345--0.556 & 0.873 & 0.830--0.911 \\
LR: ASA + age + sex + emergency & 0.485 & 0.395--0.581 & 0.914 & 0.877--0.944 \\
LR: above + NEWS2 & 0.610 & 0.514--0.707 & 0.940 & 0.911--0.964 \\
POSSUM physiological score & 0.448 & 0.343--0.557 & 0.923 & 0.893--0.949 \\
P-POSSUM (pre-operative items) & 0.466 & 0.371--0.575 & 0.925 & 0.895--0.951 \\
\midrule
Chance reference & 0.043 & -- & 0.500 & -- \\
\bottomrule
\end{tabular}
\end{table*}

Individual ensemble members achieve AUPRC 0.621, 0.616 and 0.637, with AUROC 0.962, 0.959
and 0.963. This describes sensitivity to three random initialisations on one split; it is
not a significance threshold for model differences. Median per-patient standard deviation
of raw predicted risk is 0.014 (90th percentile 0.122), a disagreement diagnostic rather
than a calibrated uncertainty interval.

\subsection{Operating point and calibration}
The validation-selected F1 threshold is 0.698. At this threshold, 71 of 94 test deaths are
identified (sensitivity 75.5\%), with precision 51.1\% and 68 false positives
(Table~\ref{tab:operating}). The threshold optimised on the test set itself is not used
for the reported operating point. Clinical threshold selection would require a specified
utility or acceptable false-alarm burden beyond this F1 criterion.
Precision depends on prevalence. If the observed sensitivity (75.5\%) and specificity
(96.8\%) transferred unchanged to the source event rate of 0.47\%, precision would fall from
51.1\% to approximately 9.9\%: about 36 alerts per 1,000 patients, of which roughly one in
ten would be a death. This is an arithmetic projection, not a measured result.

\begin{table}[t]
\caption{Single-model test operating point and calibration. The threshold is selected on
validation raw scores; recalibration is fitted separately on validation logits.}
\label{tab:operating}
\centering\small
\begin{tabular}{@{}lr@{}}
\toprule
Quantity & Value \\
\midrule
Raw-score threshold & 0.698 \\
Sensitivity / precision & 75.5\% / 51.1\% \\
True positives / false negatives & 71 / 23 \\
True negatives / false positives & 2,027 / 68 \\
Raw / recalibrated Brier score & 0.0407 / 0.0238 \\
Mean raw / recalibrated risk & 9.09\% / 4.41\% \\
Observed test positive fraction & 4.29\% \\
\bottomrule
\end{tabular}
\end{table}

\begin{figure}[t]
\centering
\includegraphics[width=\columnwidth]{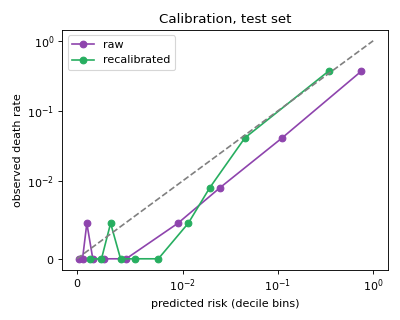}
\caption{Single-model test calibration before and after validation-fitted recalibration.
Points summarise prediction-decile bins; both axes use a symmetric logarithmic scale near
zero. The dashed line is perfect calibration. Sparse-bin variation remains visible after
recalibration; no binwise confidence intervals are supplied.}
\label{fig:calibration}
\end{figure}

Validation-fitted recalibration reduces the test Brier score from 0.0407 to 0.0238 and the
mean predicted probability from 9.09\% to 4.41\% (observed 4.29\%; Figure~\ref{fig:calibration}).
These results concern the enriched subset only; calibration at source-population prevalence
requires a new evaluation.

\subsection{Cross-learning ablation}
\label{sec:ablation}
Table~\ref{tab:ablation} compares the model with and without cross-learning on the same
10,942-patient subset, split and seed. A simpler model performs just as well: isolated organ
encoders (A) matched the model with learned coupling (B), with paired $\Delta$AUPRC B$-$A of
$-0.013$ (95\% CI $-0.072$ to $+0.039$). The per-organ accounting therefore does not depend on
learned cross-system mixing, which agrees with the seed-instability of the coupling maps
reported below. Each variant was trained with a single seed; per-model scores and the
contribution of the whole-patient layer (C$-$B) will be reported in a revised version.

\begin{table}[t]
\caption{Cross-learning ablation on the subset test set (2,189 patients, 94 deaths). Paired
difference in AUPRC between the model with learned coupling (B) and isolated organ encoders
(A), on identical patients; 95\% CI from 1,000 patient-bootstrap resamples.}
\label{tab:ablation}
\centering\scriptsize
\setlength{\tabcolsep}{3pt}
\begin{tabular}{@{}lc@{}}
\toprule
Comparison & $\Delta$AUPRC (95\% CI) \\
\midrule
B$-$A: effect of cross-learning & $-0.013$ ($-0.072$ to $+0.039$) \\
\bottomrule
\end{tabular}
\end{table}

\subsection{Additive accounting and explanation reliability}
The forward-pass check confirms that the reported contributions plus the bias reconstruct
the logit. Over validation plus test patients, the mean within-patient share of absolute
contributions assigned to the whole-patient term is 11\%, with 89\% assigned to the eight
organ systems (bias excluded). These are shares of absolute logit contributions, not of
mortality probability or causal responsibility.

\begin{figure*}[t]
\centering
\includegraphics[width=0.88\textwidth]{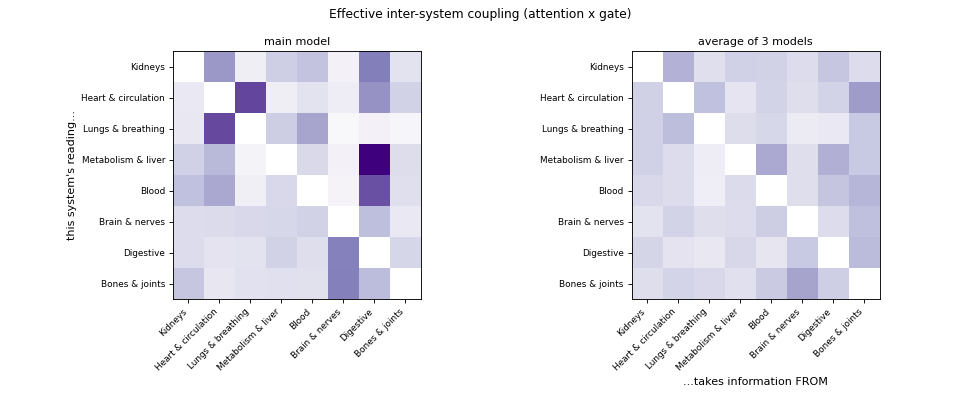}
\caption{Effective coupling (attention multiplied by gate magnitude) for the main model and
averaged over three fits, summarised on 4,377 validation/test patients. Rows receive
information from columns. Against the main model, the other fits have rank correlations
$-0.10$ and $-0.25$ and zero top-five overlap. Averaging gives a descriptive map, not evidence
that individual links are stable or clinically validated.}
\label{fig:coupling}
\end{figure*}

Learned coupling is active, and the kidney-receives-from-heart link ranks ninth of 56
links by effective strength in the main model. However, its overall coupling rankings do
not reproduce across the other two ensemble members: Spearman correlations are $-0.10$
and $-0.25$ (mean $-0.18$), and neither shares a top-five link with the main model.
Figure~\ref{fig:coupling} contrasts the main map with the ensemble average. Narrow
patient-bootstrap intervals for a fixed model's attention weights would not resolve this
between-fit instability. The findings do not establish recovered physiological relationships.

The own-system perturbation diagnostic (Table~\ref{tab:specificity}) is below 0.5 for the
neurological and musculoskeletal answers. These terms respond more to shuffling other inputs
than their own in this test batch. This limits the interpretation of organ labels even though
the final arithmetic decomposition is exact. Low neurological observation coverage provides
context, but the diagnostic does not identify the cause of this dependence.

\begin{table}[t]
\caption{Own-system sensitivity on one 1,024-patient test batch (three shuffles). Values are
ratios of mean absolute answer changes before arbitration, not fractions of predicted risk.
No confidence intervals are available.}
\label{tab:specificity}
\centering\small
\begin{tabular}{@{}lrrr@{}}
\toprule
System & $\Delta_{\rm own}$ & $\Delta_{\rm other}$ & Share \\
\midrule
Renal & 0.257 & 0.064 & 0.800 \\
Cardiovascular & 0.346 & 0.036 & 0.906 \\
Respiratory & 0.406 & 0.160 & 0.718 \\
Metabolic/hepatic & 0.275 & 0.054 & 0.836 \\
Haematology & 0.219 & 0.056 & 0.795 \\
Neurological & 0.022 & 0.107 & \textbf{0.170} \\
Gastrointestinal & 0.172 & 0.063 & 0.732 \\
Musculoskeletal & 0.037 & 0.071 & \textbf{0.344} \\
\bottomrule
\end{tabular}
\end{table}

\subsection{Full-cohort evaluation and paired clinical baselines}
\label{sec:fullcohort}
\begin{figure*}[t]
\centering
\includegraphics[width=\textwidth]{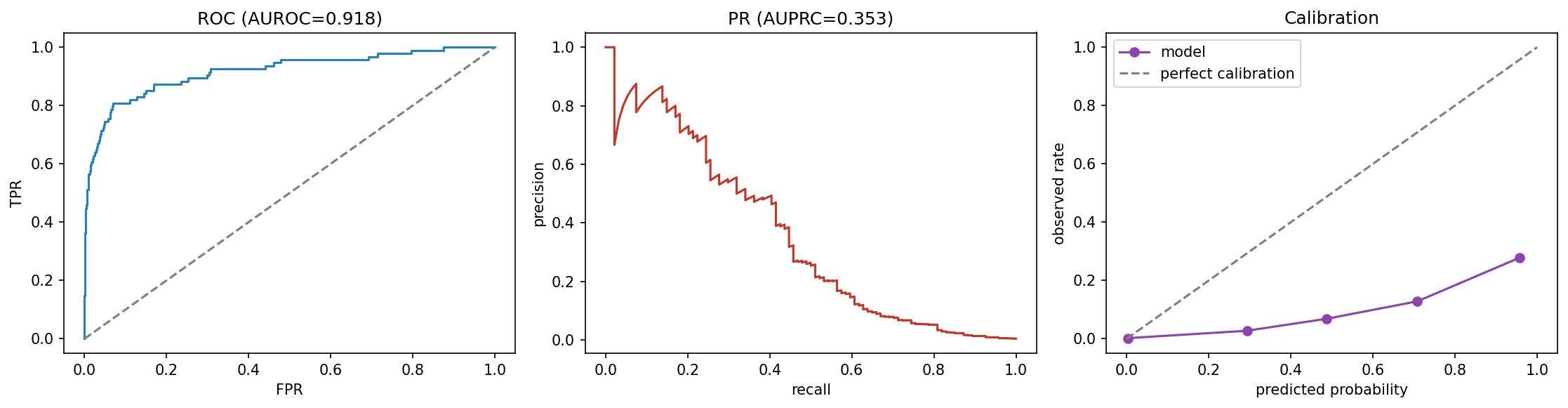}
\caption{Full-cohort test split (19,978 patients, 0.47\% event rate), v4 single model: ROC,
precision--recall and raw calibration. The chance AUPRC is 0.0047. Raw scores overestimate
risk; validation-fitted recalibration reduces the Brier score from 0.0094 to 0.0036.}
\label{fig:fullcohort}
\end{figure*}

A subsequent fully logged run evaluated all 99,886 patients (469 deaths, 0.47\%) with the
same outcome definition and the same seed-42 stratified split (19,978 test patients, 94
deaths). It used the updated model version (v4): a 64-dimensional encoder, ICD-10-PCS
procedure and ATC medication features routed to each system, and a separate surgical-context
term (urgency, ASA, department and anaesthesia type) that reads those columns exclusively.
The single model achieves test AUROC 0.918 (0.879--0.951) and AUPRC 0.353 (0.254--0.463),
against a chance AUPRC of 0.0047 (Table~\ref{tab:fullcohort}, Figure~\ref{fig:fullcohort}).
At the validation-selected threshold it identifies 38 of 94 deaths (sensitivity 40.4\%) with
precision 46.9\% (43 false positives among 19,884 survivors). Recalibration reduces the test
Brier score from 0.0094 to 0.0036 and the mean predicted risk from 1.47\% to 0.50\%. The
selected checkpoint is again early (epoch~2), with training AUPRC 0.813 against validation
0.386.

Because per-patient predictions were retained, the DNN was compared with clinical baselines
by paired bootstrap on identical test patients (Table~\ref{tab:fullcohort}). The DNN clearly
exceeds every single clinical score. Against ASA alone, $\Delta$AUPRC is $+0.177$
($+0.085$ to $+0.285$); against worst pre-operative NEWS2 alone it is $+0.173$
($+0.084$ to $+0.268$). It does not significantly outperform a seven-variable logistic
regression on ASA, age, sex, emergency status and NEWS2: $\Delta$AUROC $-0.019$
($-0.049$ to $+0.010$) and $\Delta$AUPRC $+0.027$ ($-0.068$ to $+0.117$). The pipeline's own
logged comparators gave AUPRC 0.219 for the full-feature logistic regression and 0.227 for
gradient boosting, the latter with the highest AUROC (0.965). Excluding the 11 ASA~VI test
patients (all of whom died) lowers the DNN to AUROC 0.908 and AUPRC 0.268 and the
seven-variable regression to 0.928 and 0.206; the paired AUPRC difference remains
non-significant ($+0.063$, $-0.035$ to $+0.157$).

The explanation diagnostics reproduce the subset findings. The organ terms still sum
exactly to the logit, but the whole-patient term now carries 29\% of absolute contributions
(surgical-context term 4\%, organ systems 68\%). The neurological (0.25) and musculoskeletal
(0.43) answers again depend more on other systems' inputs than their own. The strongest
learned links differ from those of the subset model, and kidney-receives-from-heart ranks 21st
of 56. An earlier unlogged uncapped run with the subset architecture gave AUROC 0.938 and AUPRC
0.303 (read from its saved figures); it is superseded by the logged run.

\begin{table}[t]
\caption{Full cohort, test split: 19,978 patients, 94 deaths (0.47\%). 95\% CIs from 1,000
patient-bootstrap resamples. $\Delta$ columns are paired differences (DNN minus baseline) on
identical patients; intervals excluding zero are in bold.}
\label{tab:fullcohort}
\centering\scriptsize
\setlength{\tabcolsep}{3pt}
\resizebox{\columnwidth}{!}{%
\begin{tabular}{@{}lcccc@{}}
\toprule
Model & AUROC & AUPRC & $\Delta$AUROC & $\Delta$AUPRC \\
\midrule
Organ-system DNN (v4) & 0.918 & 0.353 & -- & -- \\
ASA alone & 0.812 & 0.176 & \textbf{+0.106} & \textbf{+0.177} \\
Emergency flag alone & 0.831 & 0.031 & \textbf{+0.087} & \textbf{+0.322} \\
NEWS2 alone & 0.857 & 0.180 & \textbf{+0.060} & \textbf{+0.173} \\
LR: ASA, age, sex, emergency & 0.930 & 0.255 & $-0.012$ & \textbf{+0.098} \\
LR: above + NEWS2 & 0.936 & 0.326 & $-0.019$ & +0.027 \\
\midrule
Chance & 0.500 & 0.005 & -- & -- \\
\bottomrule
\end{tabular}}
\end{table}

\subsection{Sampling checks and sensitivity analyses}
SMOTENC generated 184 patients in eight strata, with 48 strata skipped and zero errors;
the previous failure to synthesise patients is therefore resolved in this run. Tomek cleanup
removed 23 real majority patients. Sequence donors came from 51 distinct real positive
patients, with maximum donor reuse 13. This confirms execution, not clinical plausibility:
synthetic NEWS2 maximum and mean distributions shifted from real-positive distributions
(KS statistics 0.357 and 0.311), although no generated score was outside the configured bounds.
Sequence augmentation changed NEWS2 band at 10.1\% of scorable points, with mean absolute
score change 0.48. Full diagnostic numbers are given in Appendix~\ref{sec:supplement}.

The completed training-size experiments are non-monotonic and differ in sampling recipe;
they do not establish a data-scaling benefit. Indexing outcomes to the first rather than
last operation changes 111 labels (1.01\% of patients), reducing positives from 469 to 358.
This is a label comparison, not a retrained-model sensitivity result. The cross-learning
ablation is reported in Section~\ref{sec:ablation}; the remaining planned architecture
ablations, imputation-accuracy benchmarks and urgency-stratified HFRS analyses were not run.

\FloatBarrier
\section{Clinical Review}
\label{sec:clinicalreview}
% Clinical review by the surgical co-author (Y. J. Ng).
% Orange boxes are placeholders produced by \surgeoninput{...} (defined in main.tex).
% Replace each box's prompt with the surgeon's text, then set \showsurgeonboxesfalse
% in main.tex so no remaining placeholder is printed in the arXiv version.

\paragraph{Note on this version.} Clinical validation is awaited. We release this preprint
now so that the method and results are available, and the content of this section reflects
the authors' current understanding pending the clinical co-author's review. The review will be
added in a revised version (Section~\ref{sec:clinicalstatus}).

The clinical co-author is reviewing three aspects of the model: the assignment of inputs to organ
systems, the plausibility of the learned cross-system links, and whether the reported
performance would support a clinical use. The feature-level review was recorded in a shared
spreadsheet with a verdict column (agree, move, unsure) for every input and a plausibility
column for every reported link. This section will summarise the verdicts and the clinical
reasoning behind them.

\subsection{System assignment of inputs}
Initial comments flagged electrolytes, lactate and CRP as multi-system markers. They also noted
that urine output and CRRT depend on cardiovascular state, that ECMO supports both respiratory
and cardiovascular failure, and that FiO$_2$ reflects the oxygen-delivery device (see the
methodology section on system assignment).

\surgeoninput{Summarise the verdicts from the ``Surgeon verdict'' column: how many inputs were
accepted, which should move or be shared between systems, and why. Rate the inputs most
important for 30-day mortality.}

\subsection{Plausibility of learned cross-system links}
Table~\ref{tab:linkreview} lists the strongest links in the full-cohort model. These links
were not reproducible across training seeds, so the review judges physiological plausibility,
not importance.

\begin{table}[h]
\caption{Strongest learned links in the full-cohort (v4) model and the clinical co-author's
verdict. ``Receiver $\leftarrow$ sender'' means the receiver system's representation draws on
the sender. Verdict: plausible (P), implausible (I) or unsure (U); verdicts will be added
once the clinical review is complete.}
\label{tab:linkreview}
\centering\scriptsize
\setlength{\tabcolsep}{3pt}
\resizebox{\columnwidth}{!}{%
\begin{tabular}{@{}rlcc@{}}
\toprule
Rank & Receiver $\leftarrow$ sender & Attention \% & Verdict \\
\midrule
1 & Respiratory $\leftarrow$ neurological & 45.6 & \\
2 & Cardiovascular $\leftarrow$ metabolic/hepatic & 48.6 & \\
3 & Renal $\leftarrow$ neurological & 44.6 & \\
4 & Musculoskeletal $\leftarrow$ gastrointestinal & 35.7 & \\
5 & Neurological $\leftarrow$ respiratory & 35.1 & \\
6 & Haematology $\leftarrow$ neurological & 18.8 & \\
\midrule
21 & Renal $\leftarrow$ cardiovascular (cardiorenal) & -- & \\
\bottomrule
\end{tabular}}
\end{table}

\surgeoninput{Give the clinical reasoning for each verdict in Table~\ref{tab:linkreview}. Does
the known cardiorenal relationship ranking only 21st of 56 matter clinically? Are any links
expected but missing?}

\subsection{Clinical approximations and inputs}
The review also covers the clinical approximations used to build the inputs: mapping a
Glasgow Coma Scale below 15 to a non-alert NEWS2 consciousness score (including for sedated
or ventilated patients), whether intravenous crystalloid volume should remain an input given
that it reflects clinician decisions, whether ASA~VI organ donors and non-surgical procedures
should be excluded, and which pre-operative signals are missing (e.g.\ transfusion,
vasopressors, cancer status).
\surgeoninput{NEWS2 consciousness: is mapping GCS $<15$ to a non-alert score (3 points)
acceptable, including for sedated or ventilated patients? IV crystalloid volume: keep it as an
input, or drop it as a marker of clinician decisions? Should ASA~VI (brain-dead organ donor)
patients and non-surgical anaesthesia/internal-medicine procedures be excluded? Which
pre-operative signals are missing (e.g.\ transfusion, vasopressors, cancer status)?}

\subsection{Clinical utility of the reported performance}
On the full cohort, the model does not outperform a seven-variable regression on ASA, age, sex,
emergency status and NEWS2 (Section~\ref{sec:fullcohort}). At the validation-selected threshold
it identifies 40\% of deaths at 47\% precision.

\surgeoninput{Is this operating point clinically useful, and for which decision (consent
discussion, critical-care booking, senior review, prehabilitation)? What false-alarm rate would
be acceptable? Does the per-system breakdown add anything a clinician would act on beyond the
seven-variable score?}

\subsection{Status of clinical validation}
\label{sec:clinicalstatus}
Clinical validation of this work is awaited, and we proceed with this version on the basis of
our current understanding. The assignment of features to organ systems, the
plausibility of the learned cross-system links and the clinical interpretation of the per-organ
explanations have not yet been independently confirmed by a clinician. The results in this
version should therefore be read as methodological, not as clinically validated. The clinical
review will be incorporated in a revised version of this preprint, and any changes it prompts to
the feature mapping will be reported as a documented update.

\FloatBarrier
\section{Conclusion}
\label{sec:conclusion}
The completed 10,942-patient INSPIRE subset experiment supports the feasibility of a shared
organ-system transformer with additive logit accounting. Single-model AUPRC is 0.621, matching
gradient boosting to three decimal places, while a three-model ensemble reaches 0.639. The
model exceeds a pre-operative P-POSSUM score (AUPRC 0.621 vs 0.466), and a cross-learning
ablation shows that isolated organ encoders perform as well as the coupled model.
Validation-based threshold selection and recalibration provide a more complete assessment than
discrimination alone, but remain conditional on a mortality-enriched, single-centre subset.

The explanation findings qualify the architectural contribution. Contributions sum exactly to
the logit, yet learned coupling rankings are unstable across fits and two organ-labelled
answers depend more strongly on other inputs in the perturbation diagnostic. These outputs
are auditable model components, not established causal or clinically actionable explanations.
The successful SMOTENC rerun also exposes a synthetic NEWS2 distribution shift requiring
further investigation.

On all 99,886 patients (0.47\% event rate) the updated model reaches AUROC 0.918 and AUPRC
0.353. Paired comparisons show that it clearly improves on ASA or NEWS2 alone, but not on a
seven-variable logistic regression using ASA, age, sex, emergency status and NEWS2. The
contribution of the architecture is therefore its auditable organ-structured output rather
than superior discrimination. That output will need explanation diagnostics that are
reproducible before it can be used clinically.

Next priorities are repeated-seed full-cohort evaluations with paired comparisons against the clinical regression, exclusion of ASA~VI organ donors, removal of
features that use future operations (e.g.\ total operation count) and training-only preprocessing thresholds; matched-recipe, repeated-seed architecture and
sampling ablations; assessment of calibration and operating points at natural prevalence;
and validation of system specificity and reproducibility. Alternative operation anchors,
external/temporal validation and the incremental contribution of HFRS also remain open.
The earlier 29-patient development experiments are superseded as predictive evidence by this
run. Concept bottlenecks and temporal attribution remain future designs, not results of the
present experiment.

% PACO-Net (future work): same layout as the diagram in
% docs/archive/results_and_history/PACO_Net_Architecture.md, section 2 "Architecture at a glance".
\definecolor{pnTeal}{HTML}{BFE6DE}
\definecolor{pnOrange}{HTML}{FAD9C1}
\definecolor{pnPurple}{HTML}{E1D0EE}
\definecolor{pnBlue}{HTML}{CFE2F5}
\definecolor{pnRed}{HTML}{F6CFCB}
\definecolor{pnDark}{HTML}{D9DEE6}
\definecolor{pnInput}{HTML}{ECECFF}
\definecolor{pnInputLine}{HTML}{9370DB}
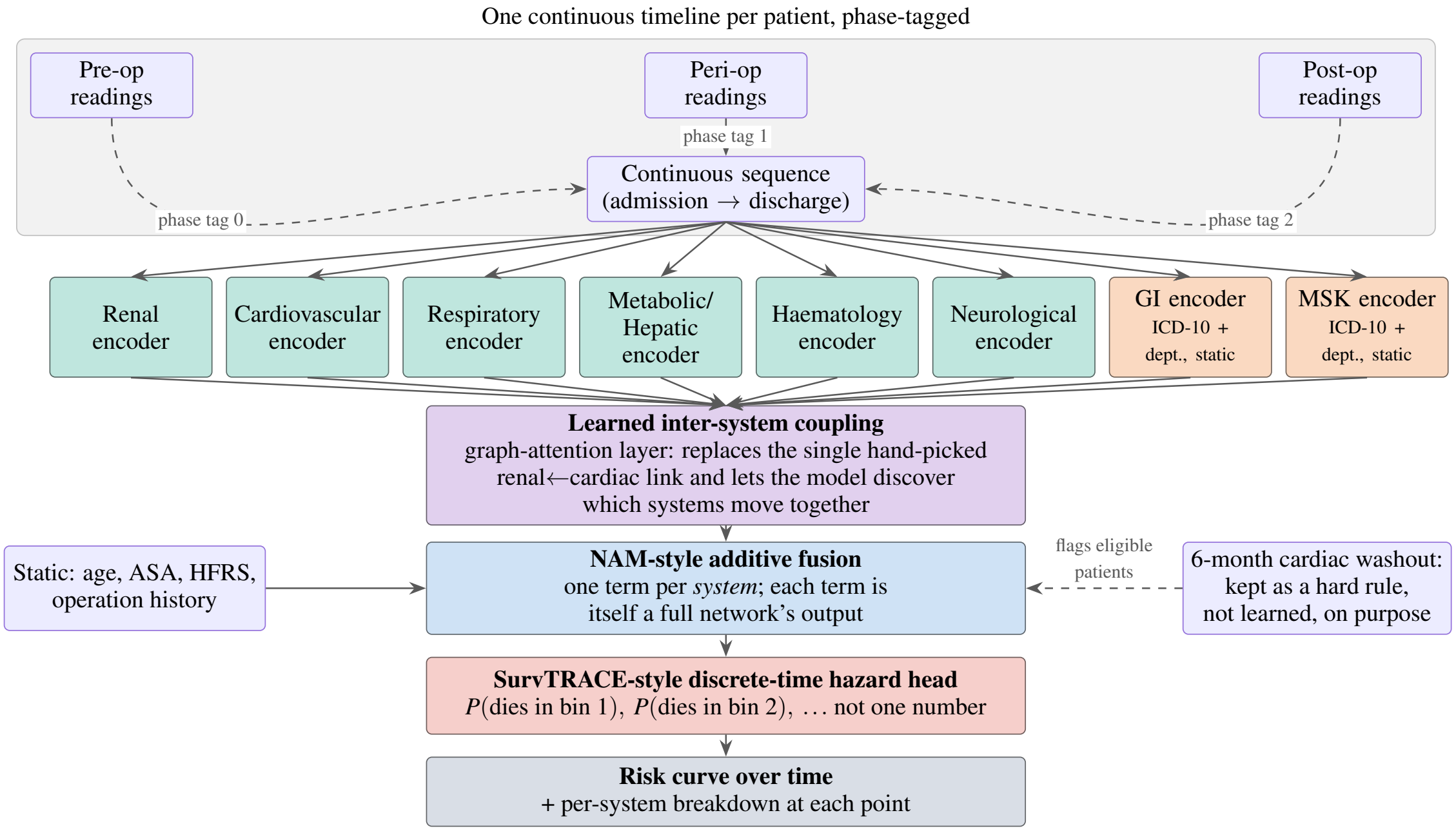
\begin{figure*}[t]
\centering
\resizebox{0.94\textwidth}{!}{%
\begin{tikzpicture}[
  font=\footnotesize,
  >={Stealth[length=2.2mm]},
  node/.style={draw, rounded corners=2pt, align=center, inner sep=3pt},
  inp/.style={node, fill=pnInput, draw=pnInputLine, text width=19mm, minimum height=8mm},
  enc/.style={node, fill=pnTeal, draw=pnTeal!45!black, text width=19mm, minimum height=13mm},
  encs/.style={node, fill=pnOrange, draw=pnOrange!45!black, text width=19mm, minimum height=13mm},
  side/.style={node, fill=pnInput, draw=pnInputLine, minimum width=34mm, minimum height=11mm},
  arr/.style={->, semithick, black!65},
  lab/.style={font=\scriptsize, fill=white, inner sep=1pt}
]
% ---------------- row 1: phase-tagged timeline
\node[inp] (pre)  at (1.6, 8.7) {Pre-op\\readings};
\node[inp] (peri) at (9.6, 8.7) {Peri-op\\readings};
\node[inp] (post) at (17.6,8.7) {Post-op\\readings};
\node[inp, text width=34mm] (tl) at (9.6, 7.35) {Continuous sequence\\(admission $\rightarrow$ discharge)};
\draw[arr, dashed] (pre.south)  to[out=-90, in=180] node[lab, pos=0.35] {phase tag 0} (tl.west);
\draw[arr, dashed] (peri.south) -- node[lab] {phase tag 1} (tl.north);
\draw[arr, dashed] (post.south) to[out=-90, in=0]   node[lab, pos=0.35] {phase tag 2} (tl.east);
\begin{scope}[on background layer]
  \node[draw=black!25, fill=black!5, rounded corners=3pt, inner sep=5pt,
        fit=(pre)(post)(tl), label={[font=\footnotesize]north:One continuous timeline per patient, phase-tagged}] {};
\end{scope}

% ---------------- row 2: eight organ-system encoders
\foreach \i/\t in {1/{Renal\\encoder}, 2/{Cardiovascular\\encoder}, 3/{Respiratory\\encoder},
                   4/{Metabolic/\\Hepatic encoder}, 5/{Haematology\\encoder}, 6/{Neurological\\encoder}}
  \node[enc] (e\i) at ({-0.45 + 2.3*\i}, 5.55) {\t};
\node[encs] (e7) at ({-0.45 + 2.3*7}, 5.55) {GI encoder\\{\scriptsize ICD-10 + dept., static}};
\node[encs] (e8) at ({-0.45 + 2.3*8}, 5.55) {MSK encoder\\{\scriptsize ICD-10 + dept., static}};
\foreach \i in {1,...,8} \draw[arr] (tl.south) -- (e\i.north);

% ---------------- row 3: learned coupling (+ side inputs)
\node[node, fill=pnPurple, draw=pnPurple!45!black, minimum width=78mm, minimum height=12mm] (cp) at (9.6, 3.75)
  {\textbf{Learned inter-system coupling}\\graph-attention layer: replaces the single hand-picked\\renal$\leftarrow$cardiac link and lets the model discover\\which systems move together};
\foreach \i in {1,...,8} \draw[arr] (e\i.south) -- (cp.north);

\node[side] (st)   at (1.9, 2.15) {Static: age, ASA, HFRS,\\operation history};
\node[side] (rule) at (17.3, 2.15) {6-month cardiac washout:\\kept as a hard rule,\\not learned, on purpose};

% ---------------- row 4: additive fusion
\node[node, fill=pnBlue, draw=pnBlue!45!black, minimum width=78mm, minimum height=11mm] (fu) at (9.6, 2.15)
  {\textbf{NAM-style additive fusion}\\one term per \emph{system}; each term is\\itself a full network's output};
\draw[arr] (cp.south) -- (fu.north);
\draw[arr] (st.east) -- (fu.west);
\draw[arr, dashed] (rule.west) -- node[lab, above=1pt, align=center] {flags eligible\\patients} (fu.east);

% ---------------- row 5: hazard head and output
\node[node, fill=pnRed, draw=pnRed!45!black, minimum width=78mm, minimum height=10mm] (hd) at (9.6, 0.75)
  {\textbf{SurvTRACE-style discrete-time hazard head}\\$P(\text{dies in bin }1),\ P(\text{dies in bin }2),\ \ldots$\ not one number};
\node[node, fill=pnDark, draw=pnDark!45!black, minimum width=78mm, minimum height=9mm] (out) at (9.6, -0.5)
  {\textbf{Risk curve over time}\\+ per-system breakdown at each point};
\draw[arr] (fu.south) -- (hd.north);
\draw[arr] (hd.south) -- (out.north);
\end{tikzpicture}}
\caption{PACO-Net (Phase-Aware, Coupled-Organ Network), proposed for future work. Pre-,
intra- and post-operative readings form one phase-tagged timeline read by organ-system
encoders. A graph-attention layer learns links between organ systems, an additive layer keeps
each system's contribution readable, and a discrete-time hazard head returns a risk curve
rather than a single 30-day probability. The design is implemented as a pipeline but has not
yet been evaluated on INSPIRE.}
\label{fig:paconet}
\end{figure*}

\paragraph{Future work: PACO-Net.} The present model uses only the five-day pre-operative
window. Figure~\ref{fig:paconet} outlines PACO-Net, a planned extension that reads
pre-operative, intra-operative and post-operative data as one phase-tagged timeline, so that the model can use the
physiological signal recorded in theatre and during recovery and update a patient's risk as
care progresses. Organ-system encoders and an additive fusion layer keep each system's
contribution readable. A graph-attention layer learns links between organ systems that can be
plotted for surgeon review, and a discrete-time hazard head \citep{wang2022survtrace} returns
a risk curve over the 30 days rather than a single probability. The pipeline has been
implemented and tested end to end on synthetic data, and its evaluation on INSPIRE is the
next step of this work.

% Appendix follows the conclusion directly (no forced page break); the reference list comes last.
\FloatBarrier
\appendix
\section{Supplementary subset analyses}
\label{sec:supplement}
\subsection{Training dynamics and training-size sensitivity}
\begin{figure*}[t]
\centering
\includegraphics[width=\textwidth]{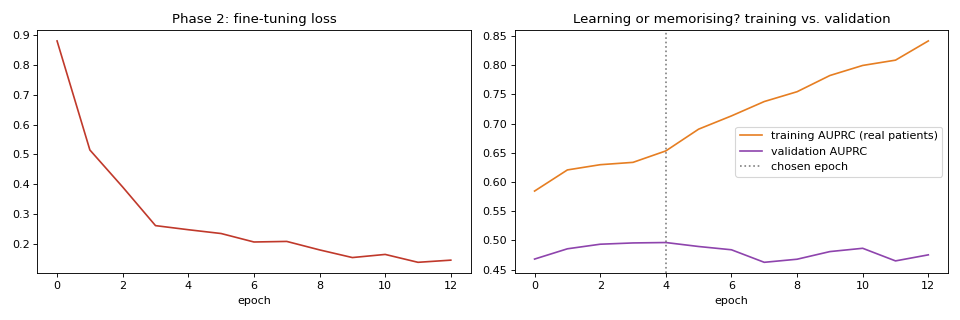}
\caption{Fine-tuning loss and training/validation AUPRC. The dotted line marks the selected
checkpoint, epoch 4; fitting stops at epoch 12. Training scores use 5,000 real training
patients, whereas validation uses all 2,188 validation patients.}
\label{fig:training}
\end{figure*}

The selected main-model checkpoint (logged epoch 4) has training AUPRC 0.653 versus validation
0.496, a gap of 0.157. Training AUPRC is measured on a fixed 5,000-patient real-training
sample containing 215 deaths. Figure~\ref{fig:training} shows continuing training improvement
without corresponding validation improvement; this motivates reporting the selected checkpoint
rather than the final epoch. The reconstruction curve is not evidence by itself that learned
cross-system relationships are clinically valid.

Table~\ref{tab:learning} records the completed training-size experiment. Smaller fits use real
patients and sequence augmentation but omit SMOTENC; preprocessing statistics remain those
fitted for the main training split. Consequently, this is not a controlled comparison varying
only the amount of available data. Each row is a single fit and the existing held-out sets
are reused. The half-size model's test AUPRC of 0.671 should not be selected as a new headline
result by inspecting the test set.

\begin{table}[t]
\caption{Exploratory training-size results. Counts are real patients after majority cleanup.
The 100\% row also uses synthetic static records; the smaller fits do not.}
\label{tab:learning}
\centering\small
\begin{tabular}{@{}rrrrr@{}}
\toprule
Fraction & Patients & Deaths & Val AP & Test AP \\
\midrule
25\% & 1,635 & 70 & 0.507 & 0.623 \\
50\% & 3,271 & 141 & 0.521 & 0.671 \\
100\% & 6,542 & 281 & 0.496 & 0.621 \\
\bottomrule
\end{tabular}
\end{table}

\subsection{Outcome anchor and additional diagnostics}
\begin{table}[t]
\caption{Outcome-definition sensitivity in the same 10,942 patients. No model was retrained
under the alternative anchor.}
\label{tab:labels}
\centering\small
\begin{tabular}{@{}lr@{}}
\toprule
Definition or comparison & Patients \\
\midrule
Positive: last-operation anchor & 469 \\
Positive: first-operation anchor & 358 \\
Last/first labels disagree & 111 (1.01\%) \\
Folder/recomputed last-op disagree & 473 \\
\bottomrule
\end{tabular}
\end{table}

The 111 first/last-operation disagreements are last-operation positives and first-operation
negatives. This is 23.7\% of the 469 current positive labels, demonstrating that the anchor
choice materially affects the event definition despite the small percentage of all patients.

The cardiac-recovery flag is present for 112 patients. Their mean cardiovascular contribution
is $-0.735$ (SD 0.975), compared with $-1.913$ (SD 0.923) among 10,830 unflagged patients.
These summaries pool training and held-out patients and do not adjust for case mix, so they
are descriptive rather than an effect estimate or validation of the flag. Median raw
predicted risk among the 51 sequence-donor training deaths is 0.739 versus 0.963 for the
230 other training deaths. This comparison alone cannot rule out memorisation.

The saved patient-trajectory demonstration gives raw predictions of approximately 0.96 at
five cutoffs and 0.99 at the last. Its static features are held at full-window values while
time-series inputs are truncated. We therefore do not present this as prospective early-warning
validation or evidence that a particular measurement caused the risk change.

\subsection{Coverage and NEWS2 sampling diagnostics}
\begin{figure}[!htbp]
\centering
\includegraphics[width=0.92\columnwidth]{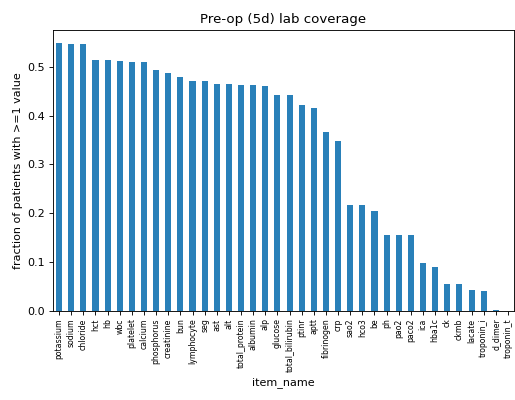}\\[2pt]
\includegraphics[width=0.92\columnwidth]{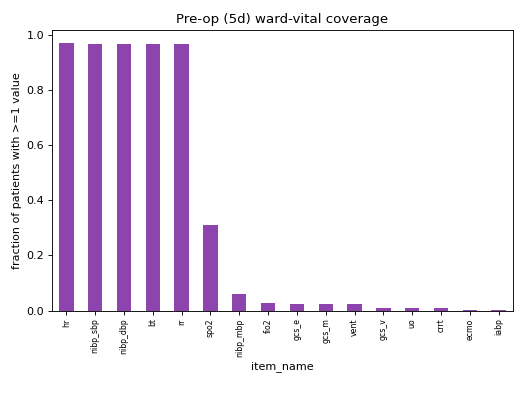}
\caption{Pre-operative feature coverage in the loaded subset: fraction of patients with at
least one laboratory (top) or ward-vital (bottom) observation. This patient-level measure
differs from tensor-cell coverage after resampling. It does not describe the full source
population.}
\label{fig:coverage}
\end{figure}

The recorded observed-cell fractions are 5.3\% renal, 12.7\% cardiovascular, 5.8\% respiratory,
7.7\% metabolic/hepatic, 6.0\% haematology and 1.1\% neurological. These masks mark
nearest-observation grid assignments, not measurements at exact grid timestamps.

Among the 10,555 patients with scorable NEWS2, mortality fractions are 1.84\% in the low band
($n=10,032$), 34.24\% in the medium band ($n=184$), and 59.00\% in the high band ($n=339$).
These are descriptive rates in the mortality-enriched sample, not population risks or an
independent validation of the scoring approximations.

\begin{table}[!htbp]
\caption{NEWS2 sampling diagnostics. Static-score comparisons use the 270 real positive
training patients with available scores and 184 synthetic records; sequence comparisons use
7,547 scorable time points before and after augmentation. No out-of-range synthetic scores
were reported, but the distributions shifted.}
\label{tab:news2}
\centering\scriptsize
\begin{tabular}{@{}lrrr@{}}
\toprule
Measure & Maximum & Mean & Sequence \\
\midrule
Median before / after & 6.00 / 2.61 & 3.07 / 1.16 & 3.00 / 3.00 \\
Mean before / after & 6.39 / 3.95 & 3.67 / 2.30 & 4.01 / 3.56 \\
KS statistic & 0.357 & 0.311 & 0.069 \\
Mean absolute score change & -- & -- & 0.481 \\
Time points changing band & -- & -- & 10.1\% \\
\bottomrule
\end{tabular}
\end{table}

\begin{figure}[!htbp]
\centering
\includegraphics[width=0.92\columnwidth]{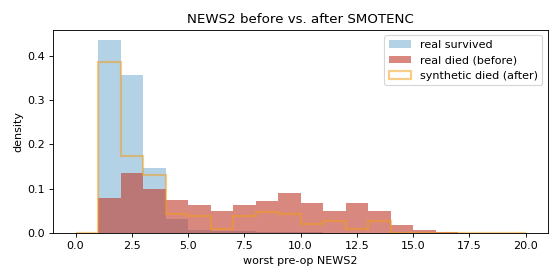}
\caption{NEWS2 maximum distributions for real and synthetic training records. Synthetic
positive records have lower scores than real positives (Table~\ref{tab:news2}); staying
within score bounds is insufficient to establish distributional or clinical plausibility.}
\label{fig:news2}
\end{figure}

% Place every appendix figure/table before the references (references come last).
\FloatBarrier
\bibliographystyle{apalike}
{\small
\bibliography{references}}

@article{shickel2023,
  author  = {Shickel, Benjamin and Loftus, Tyler J. and Ruppert, Matthew and Upchurch, Gilbert R. and Ozrazgat-Baslanti, Tezcan and Rashidi, Parisa and Bihorac, Azra},
  title   = {Dynamic predictions of postoperative complications from explainable, uncertainty-aware, and multi-task deep neural networks},
  journal = {Scientific Reports},
  volume  = {13},
  year    = {2023},
  doi     = {10.1038/s41598-023-27418-5}
}

@article{nela,
  author  = {Eugene, N. and Oliver, C. M. and Bassett, M. G. and Poulton, T. E. and Kuryba, A. and Johnston, C. and Anderson, I. D. and Moonesinghe, S. R. and Grocott, M. P. and Murray, D. M. and Cromwell, D. A. and Walker, K.},
  title   = {Development and internal validation of a novel risk adjustment model for adult patients undergoing emergency laparotomy surgery: the {National Emergency Laparotomy Audit} risk model},
  journal = {British Journal of Anaesthesia},
  volume  = {121},
  number  = {4},
  pages   = {739--748},
  year    = {2018},
  doi     = {10.1016/j.bja.2018.06.026}
}

@article{inspire2022,
  author  = {Lim, Leerang and Lee, Hyeonhoon and Jung, Chul-Woo and Sim, Dayeon and Borrat, Xavier and Pollard, Tom J. and Celi, Leo A. and Mark, Roger G. and Vistisen, Simon T. and Lee, Hyung-Chul},
  title   = {{INSPIRE}, a publicly available research dataset for perioperative medicine},
  journal = {Scientific Data},
  volume  = {11},
  pages   = {655},
  year    = {2024},
  doi     = {10.1038/s41597-024-03517-4}
}

@article{gilbert2018,
  author  = {Gilbert, Thomas and Neuburger, Jenny and Kraindler, Joshua and Keeble, Eilis and Smith, Paul and Ariti, Cono and Arora, Sandeepa and Street, Andrew and Parker, Stuart and Roberts, Helen C. and Bardsley, Martin and Conroy, Simon},
  title   = {Development and validation of a {Hospital Frailty Risk Score} focusing on older people in acute care settings using electronic hospital records: an observational study},
  journal = {The Lancet},
  volume  = {391},
  number  = {10132},
  pages   = {1775--1782},
  year    = {2018},
  doi     = {10.1016/S0140-6736(18)30668-8}
}

@inproceedings{choi2016retain,
  author    = {Choi, Edward and Bahadori, Mohammad Taha and Sun, Jimeng and Kulas, Joshua and Schuetz, Andy and Stewart, Walter},
  title     = {{RETAIN}: An Interpretable Predictive Model for Healthcare using Reverse Time Attention Mechanism},
  booktitle = {Advances in Neural Information Processing Systems},
  volume    = {29},
  year      = {2016}
}

@inproceedings{koh2020cbm,
  author    = {Koh, Pang Wei and Nguyen, Thao and Tang, Yew Siang and Mussmann, Stephen and Pierson, Emma and Kim, Been and Liang, Percy},
  title     = {Concept Bottleneck Models},
  booktitle = {Proceedings of the 37th International Conference on Machine Learning (ICML)},
  series    = {Proceedings of Machine Learning Research},
  volume    = {119},
  year      = {2020}
}

@inproceedings{bento2021timeshap,
  author    = {Bento, Jo{\~a}o and Saleiro, Pedro and Cruz, Andr{\'e} F. and Figueiredo, M{\'a}rio A. T. and Bizarro, Pedro},
  title     = {{TimeSHAP}: Explaining Recurrent Models through Sequence Perturbations},
  booktitle = {Proceedings of the 27th ACM SIGKDD Conference on Knowledge Discovery and Data Mining (KDD)},
  year      = {2021}
}

@techreport{rcp2017news2,
  author      = {{Royal College of Physicians}},
  title       = {{National Early Warning Score (NEWS) 2}: Standardising the Assessment of Acute-Illness Severity in the {NHS}},
  institution = {Royal College of Physicians},
  address     = {London},
  year        = {2017}
}

@article{zeng2025iocmt,
  author  = {Zeng, Zhixuan and Liu, Yang and Yao, Shuo and Lin, Minjie and Cai, Xu and Nan, Wenbin and Xie, Yiyang and Gong, Xun},
  title   = {Inter-organ correlation based multi-task deep learning model for dynamically predicting functional deterioration in multiple organ systems of {ICU} patients},
  journal = {BioData Mining},
  volume  = {18},
  pages   = {31},
  year    = {2025},
  doi     = {10.1186/s13040-025-00445-w}
}

@article{smote2002,
  author  = {Chawla, Nitesh V. and Bowyer, Kevin W. and Hall, Lawrence O. and Kegelmeyer, W. Philip},
  title   = {{SMOTE}: Synthetic Minority Over-sampling Technique},
  journal = {Journal of Artificial Intelligence Research},
  volume  = {16},
  pages   = {321--357},
  year    = {2002},
  doi     = {10.1613/jair.953}
}

@article{ronco2008cardiorenal,
  author  = {Ronco, Claudio and House, Andrew A. and Haapio, Mikko},
  title   = {Cardiorenal syndrome: refining the definition of a complex symbiosis gone wrong},
  journal = {Intensive Care Medicine},
  volume  = {34},
  number  = {5},
  pages   = {957--962},
  year    = {2008},
  doi     = {10.1007/s00134-008-1017-8}
}

@inproceedings{wang2022survtrace,
  author    = {Wang, Zifeng and Sun, Jimeng},
  title     = {{SurvTRACE}: Transformers for Survival Analysis with Competing Events},
  booktitle = {Proceedings of the 13th ACM International Conference on Bioinformatics, Computational Biology and Health Informatics (BCB)},
  pages     = {49:1--49:9},
  year      = {2022},
  doi       = {10.1145/3535508.3545521}
}

@inproceedings{agarwal2021nam,
  author    = {Agarwal, Rishabh and Melnick, Levi and Frosst, Nicholas and Zhang, Xuezhou and Lengerich, Ben and Caruana, Rich and Hinton, Geoffrey E.},
  title     = {Neural Additive Models: Interpretable Machine Learning with Neural Nets},
  booktitle = {Advances in Neural Information Processing Systems},
  volume    = {34},
  year      = {2021}
}

@article{copeland1991possum,
  author  = {Copeland, G. P. and Jones, D. and Walters, M.},
  title   = {{POSSUM}: a scoring system for surgical audit},
  journal = {British Journal of Surgery},
  volume  = {78},
  number  = {3},
  pages   = {355--360},
  year    = {1991},
  doi     = {10.1002/bjs.1800780327}
}

@article{prytherch1998ppossum,
  author  = {Prytherch, D. R. and Whiteley, M. S. and Higgins, B. and Weaver, P. C. and Prout, W. G. and Powell, S. J.},
  title   = {{POSSUM} and {Portsmouth} {POSSUM} for predicting mortality},
  journal = {British Journal of Surgery},
  volume  = {85},
  number  = {9},
  pages   = {1217--1220},
  year    = {1998},
  doi     = {10.1046/j.1365-2168.1998.00840.x}
}
\end{document}